\documentclass[10pt,twocolumn,letterpaper]{article}

\usepackage[pagenumbers]{cvpr} %
\usepackage{booktabs}
\usepackage{graphicx}
\usepackage{tabularx}
\usepackage{array}
\usepackage[table]{xcolor}
\definecolor{oursblue}{RGB}{232,242,252}

\usepackage{cuted} %
\usepackage{currfile} %
\usepackage{caption} %

\usepackage{etoc}

\usepackage{makecell}
\usepackage{titletoc}
\usepackage{minitoc}
\usepackage{tcolorbox}
\definecolor{cvprblue}{rgb}{0.21,0.49,0.74}
\usepackage[pagebackref,breaklinks,colorlinks,allcolors=cvprblue]{hyperref}

\def\confName{CVPR}
\def\confYear{2027}

\title{%
  \mbox{%
    \raisebox{-0.15em}{%
      \includegraphics[height=1.15em]{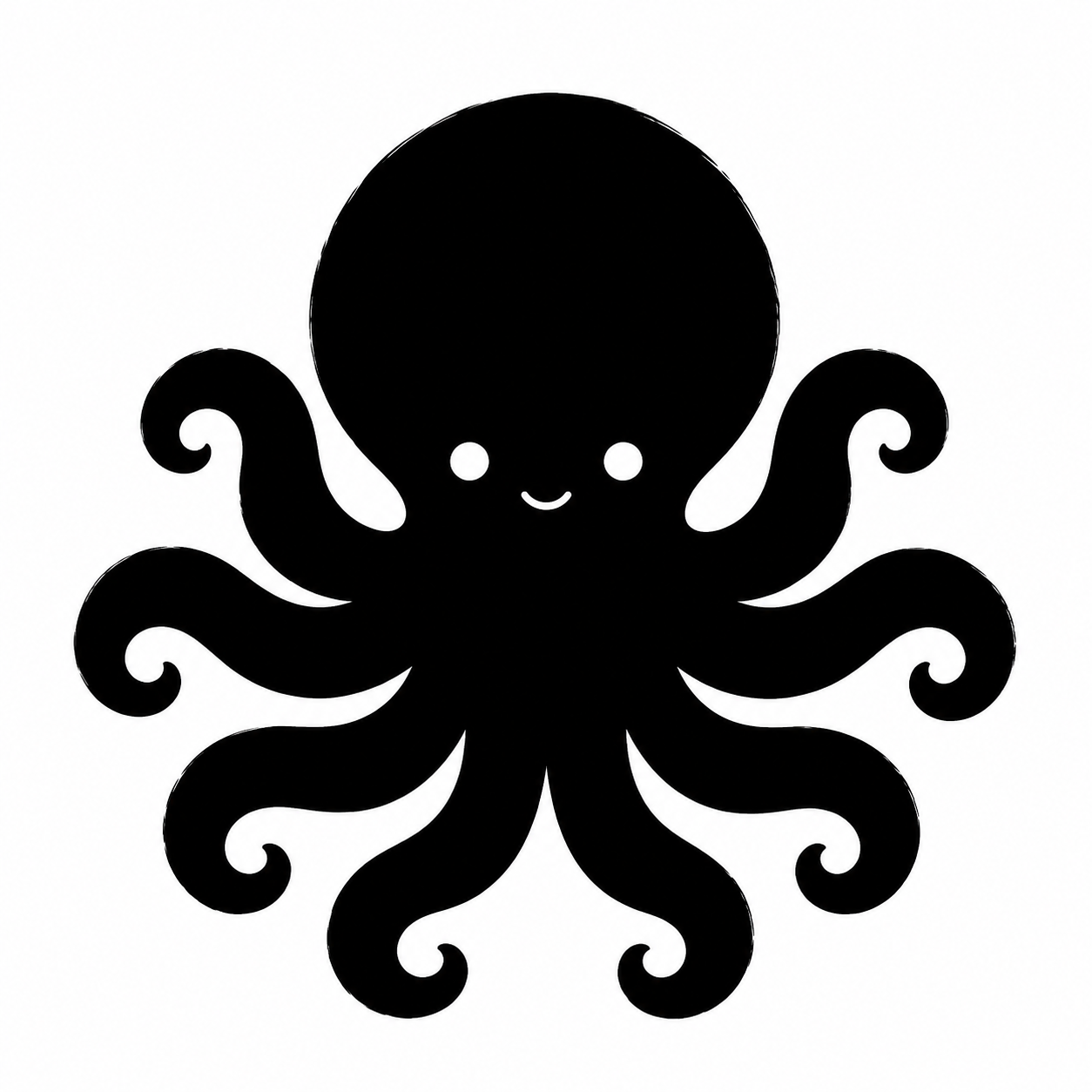}%
    }%
    \hspace{0.25em}OctoPhys:%
  }
  Orthogonal Disentanglement of Concurrent Events
  for Physically Plausible Video Generation
}

\author{
{\fontsize{11}{13}\selectfont
Tahira Kazimi$^{1}$ \hspace{0.5mm}
Connor Dunlop$^{1}$ \hspace{0.5mm}
Shubhankar Borse$^{2}$ \hspace{0.5mm}
Munawar Hayat$^{2}$ \hspace{0.5mm}
Fatih Porikli$^{2}$ \hspace{0.5mm}
Pinar Yanardag$^{1}$
} \\[2mm]
{\fontsize{11}{13}\selectfont
$^{1}$Virginia Tech \hspace{5mm}
$^{2}$Qualcomm AI Research
} \\
{\href{https://octophys.github.io/}
{\fontsize{11}{13}\selectfont \texttt{octophys.github.io}}}
}

\begin{document}
\maketitle
\begin{strip}
    \centering
    \vspace{-1.5cm}

    \includegraphics[width=\textwidth]{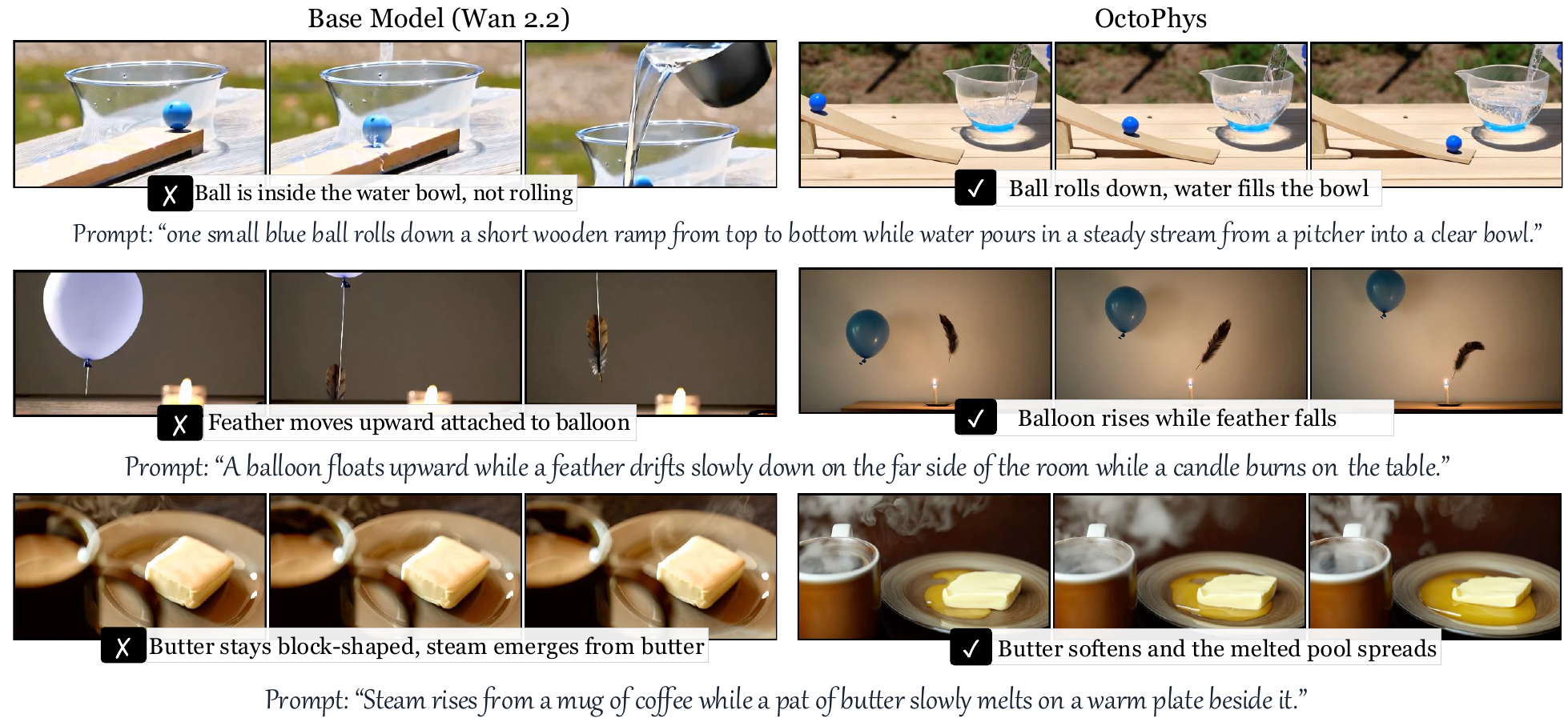}
\vspace{-2em}
    \captionof{figure}{
        \textbf{Disentangling concurrent physical events with OctoPhys.} Each row compares the base model Wan 2.2 (left) with OctoPhys (right) under the same prompt. The base model entangles independent events such as grouping \textit{water bowl with ball} (top) , coupling \textit{a feather’s motion to a rising balloon} (middle), originating \textit{steam from the butter} and failing to capture the requested dynamics, leaving \textit{butter} largely unchanged (bottom). OctoPhys depicts the concurrent processes more faithfully: \textit{ball rolling} while \textit{water is pouring separately}, a \textit{balloon rises} while a \textit{feather falls}, and \textit{butter softens and melts} while \textit{coffee steams}.
    }
\vspace{-1em}
    \label{fig:teaser}
\end{strip}

\begin{abstract}
Recent video generation models produce visually compelling videos, yet they often struggle to depict physically plausible dynamics. This challenge becomes more pronounced when multiple physical events unfold simultaneously: models may entangle distinct behaviors, assigning the effects of one event to the objects involved in another. For example, a scene depicting `smoke rising from an incense stick and honey dripping from a spoon' may instead show smoke emerging from the spoon. To address this, we introduce OctoPhys, a novel framework for disentangling concurrent physical events via an orthogonality objective that discourages interference between independent events and an alignment objective that promotes physically plausible dynamics for each event. Our experiments across VideoPhy2, OctoPhysBench, and Physics-IQ, covering both single and multiple physical events, show that OctoPhys substantially improves physical plausibility over the base model and outperforms existing approaches. We also release OctoPhysBench, a benchmark for evaluating the physical plausibility of generated videos depicting multiple concurrent physical events.
\end{abstract}
    
\section{Introduction}
\label{sec:intro}

\begin{figure*}[t]
  \centering
  \includegraphics[width=\linewidth]{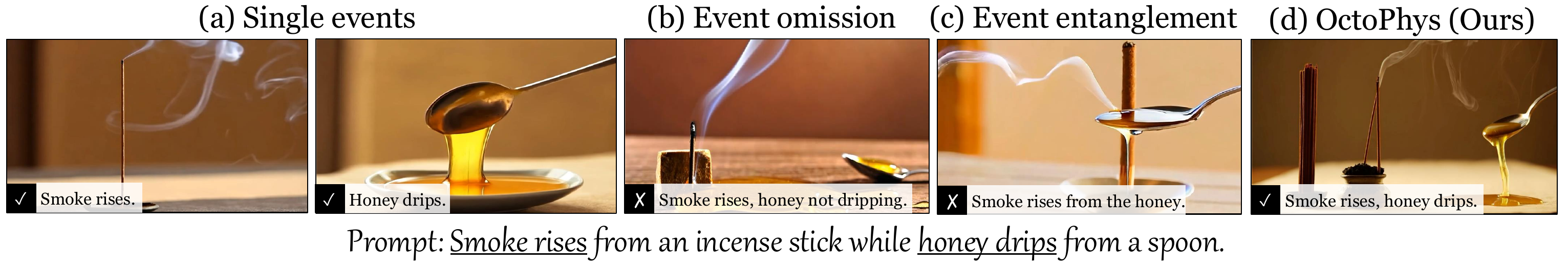}
  \vspace{-2em}
  \caption{\textbf{Omission and entanglement of concurrent physical events.}
The two physical events are generated correctly in isolation, but combining them can lead to event omission or unintended coupling, such as omitting honey dripping, or smoke emerging from the honey, respectively. OctoPhys preserves both requested events while keeping their dynamics distinct.}
  \label{fig:motivation}
  \vspace{-1.5em}
\end{figure*}
Recent advances in diffusion and flow-matching
models~\cite{lipman2022flow,song2020denoising} have enabled
video generation with high visual fidelity and increasingly
coherent motion~\cite{wan2025wan,yang2024cogvideox}. These
capabilities have encouraged interest in video models as
learned world simulators~\cite{kang2024far,ali2025world},
whose usefulness depends on how faithfully they depict the
evolution of physical scenes. Yet visually convincing videos
can still contain implausible collisions, fluid motion, and
material behavior~\cite{kang2024far,li2025pisa}. A scene may
contain the expected objects while failing to capture how
they should move, change, or interact. Physical plausibility
therefore requires faithful generation of the events
unfolding throughout a video.

These limitations become more apparent when several
physical events occur \textit{simultaneously}. Consider the prompt
\emph{``Smoke rises from an incense stick while honey drips from a spoon.''} (Fig. \ref{fig:motivation}). The model must depict \textit{smoke rising} from
the incense and \textit{honey dripping} from the spoon (Fig. \ref{fig:motivation}, \textbf{a}), with each
process retaining its characteristic dynamics. However, when two such events are combined, a generated
video may exhibit \textit{\textbf{event omission}}, depicting the
\textit{smoke} but leaving out the \textit{dripping honey} (Fig. \ref{fig:motivation}, \textbf{b}), or
\textit{\textbf{event entanglement}}, incorrectly tangling the \textit{smoke}
to the \textit{honey} in the spoon (Fig. \ref{fig:motivation}, \textbf{c}). Therefore the  challenge is to generate these physical events together while preserving their individual dynamics and keeping each physical effect associated with the correct objects.

Prior work improves physical plausibility through simulation
and rendering~\cite{liu2024physgen,lv2024gpt4motion,chen2025fluid},
fine-tuning~\cite{cai2025phygdpo,wang2025prophy}, and
inference-time
guidance~\cite{yang2025vlipp,huang2025planning,xue2025phyt2v,shaulov2025flowmo,jang2026self}.
Simulation provides direct control over scene dynamics when
the relevant geometry and physical processes can be specified,
while learning-based and inference-time methods offer
complementary ways to guide physical behavior. Most of these methods improve physical behavior across the scene as a whole, rather than for the individual events unfolding within it. Prior work~\cite{kazimi2026hiphy} addresses scenes with several concurrent events, but through prompt optimization for a frozen generator, leaving its representation of those events untouched. We instead disentangle concurrent physical events directly within the video generator. 

We introduce \textbf{OctoPhys}, a novel framework that trains the generator under two objectives: \textit{orthogonality}, which discourages interference between independent events, and \textit{alignment}, which promotes physically plausible dynamics for each event.  Our framework
leverages a video generator's latent features to represent
individual physical events and encourages disentanglement
by penalizing overlap between their influences on these
features. To promote physically plausible generation while
disentangling concurrent events, we align these event
representations with the spatiotemporal structure captured
by a frozen V-JEPA~2 \cite{assran2025v} video encoder. Our alignment objective
encourages the generator to faithfully depict each requested
physical event, while orthogonality objective discourages
unintended coupling between independent processes. Our contributions are as follows:

\begin{itemize}
\setlength{\itemsep}{0.15em}

\item We introduce \textbf{OctoPhys}, a novel framework for
disentangling concurrent physical events through two
complementary objectives: orthogonality to discourage
interference between independent processes, and alignment
to promote physically plausible dynamics for each event.

\item We   introduce \textbf{OctoPhysBench}, a benchmark
    for evaluating the physical plausibility of generated
    videos depicting multiple concurrent physical events, which will be released  publicly to support
    further research in this setting.

\item OctoPhys achieves the highest joint physical commonsense and semantic alignment scores on both VideoPhy2~\cite{bansal2025videophy} and OctoPhysBench, outperforming the strongest baselines by 4.0 and 12.5 points, respectively. It also achieves the highest overall score on Physics-IQ~\cite{motamed2026generative}. Our ablations demonstrate the complementary benefits of event-conditioned alignment and orthogonality.
\end{itemize}

\section{Related Work}

\begin{figure*}[t]
  \centering
  \includegraphics[width=\linewidth]{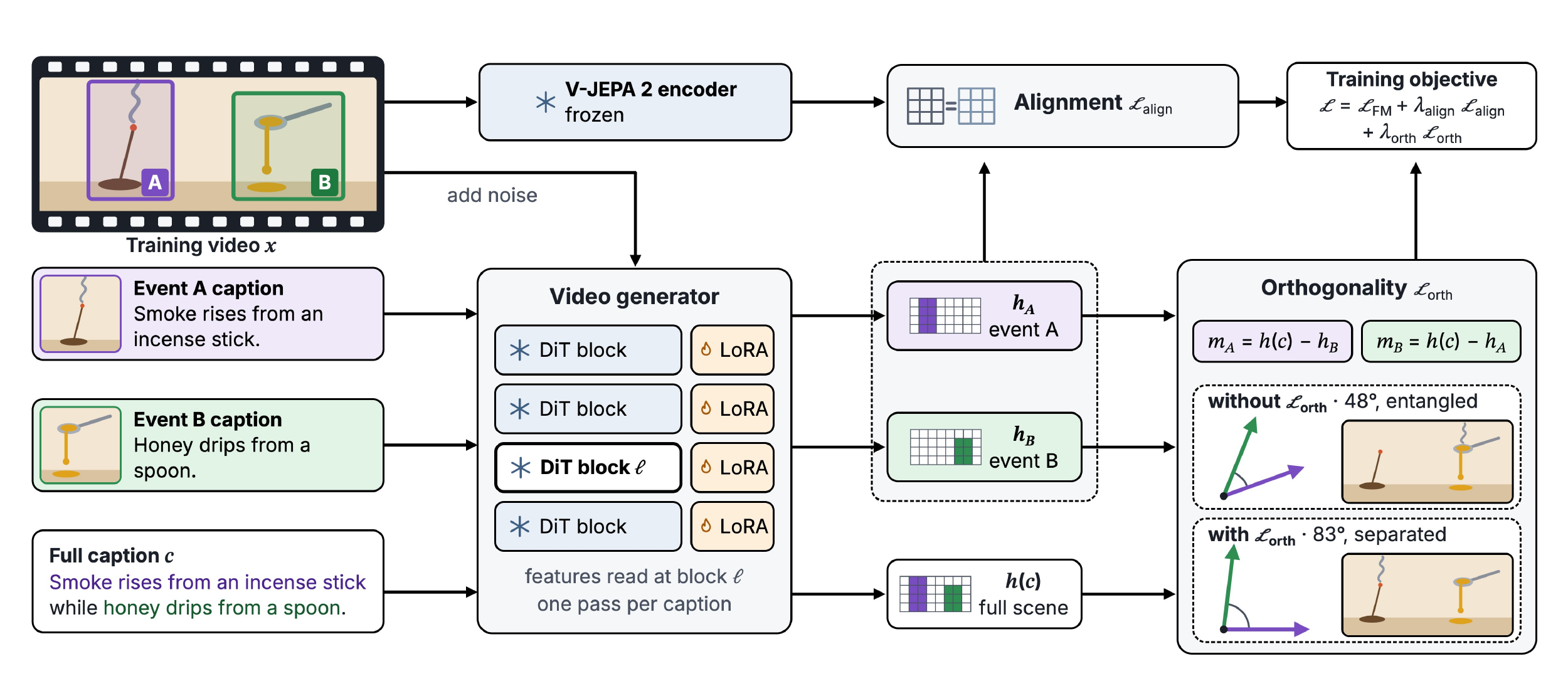}
  \vspace{-3em}
\caption{\textbf{Overview of OctoPhys.} A training video $x$ contains
concurrent physical events (here, \emph{A}: rising smoke and \emph{B}:
dripping honey), each described by a local event caption alongside the full
caption $c$. A frozen Wan~2.2 DiT with trainable LoRA adapters processes the
same noised video once per caption, giving event features $h_A$, $h_B$ and
full-scene features $h(c)$. \textbf{Alignment} ($\mathcal{L}_{\text{align}}$)
matches the token-similarity structure of each event's features to that of
frozen V-JEPA~2 features of the clean video, so every event is depicted with
plausible dynamics. \textbf{Orthogonality} ($\mathcal{L}_{\text{orth}}$)
penalizes directional overlap between the event-conditioned feature
differences $m_A$ and $m_B$; in this example their mean angle increases from
$48^\circ$ to $83^\circ$, and the smoke no longer rises from the honey. Both
terms are added to the flow-matching loss $\mathcal{L}_{\text{FM}}$ (schedule
weights omitted). Event captions and V-JEPA~2 are used only during training;
at inference, OctoPhys generates from the full caption alone.}
\label{fig:framework}
  \vspace{-1.5em}
\end{figure*}
\textbf{Physically Plausible Video Generation.}
Video generators learn visual and motion priors from large-scale data, yet still struggle with physical plausibility and unfamiliar dynamics~\cite{motamed2026generative,kang2024far}.
One approach improves these priors during training.
For example, PhyGDPO~\cite{cai2025phygdpo} combines
physics-augmented video data with preference optimization
to favor physically consistent outputs.
Another line draws on simulation, geometry, and rendering, using physically specified trajectories to guide generation~\cite{liu2024physgen,lv2024gpt4motion,foo2026physical}.
Other methods use geometric constraints to improve
3D consistency~\cite{kupyn2025epipolar,wang2026orthophys} or draw
supervision from rendered
scenes~\cite{an2026vggrpo}. These approaches can provide
direct control over selected dynamics, with their
coverage depending on the phenomena supported by the
underlying simulator or scene representation.
Physical guidance can also be introduced at inference.
Some methods plan the scene through structured
intermediate representations~\cite{yang2025vlipp,huang2025planning,wang2026chain},
while others use verifier feedback~\cite{xue2025phyt2v},
counterfactual guidance~\cite{hao2025enhancing},
or refine candidate generations through test-time
optimization~\cite{shaulov2025flowmo,jang2026self}.
HiPhy~\cite{kazimi2026hiphy} addresses scenes
with multiple physical events by prompt optimization and expansion
for a frozen video generator; limiting its capability to the input prompt. OctoPhys addresses the same compositional
setting by training the video generator to represent
concurrent events and reduce interference between
independent ones.\\
\textbf{Physical Representations for Video Generation.}
VideoREPA~\cite{zhang2025videorepa} transfers physical
knowledge from a pretrained video encoder by aligning
spatiotemporal token relations. LDO~\cite{luo2026predictive}
aligns diffusion features with dynamics predicted by
V-JEPA~2 and uses the predictor as a critic for GRPO.
PHANTOM~\cite{shen2026phantom} jointly predicts video
and latent physical dynamics through coupled branches,
while ProPhy~\cite{wang2025prophy} routes physics experts
at the token level. OctoPhys focuses on how concurrent
events are represented within a shared generator.
It aligns features conditioned on local event descriptions
with video encoder features and penalizes directional
overlap between the feature changes associated with
causally independent event groups.

\section{Method}
\label{sec:method}
Consider a video in which smoke rises from an incense stick while honey drips from a spoon (Fig.~\ref{fig:framework}). Although each event may be depicted plausibly in isolation, generating them together can lead to event omission or unintended coupling. In the base model, smoke incorrectly originates from honey rather than the incense stick, and the angles between the feature directions associated with the two events have a mean of $48^\circ$ across video tokens (bottom right). With OctoPhys, however, the smoke and honey follow distinct trajectories, while the average angle between their feature directions shifts closer to $90^\circ$, reaching a mean of $83^\circ$. Our goal is therefore to satisfy two complementary requirements: \textit{event completeness}, where each requested event is depicted with physically plausible dynamics, addressing event omission; and \textit{event separation}, where independent events retain their respective dynamics without cross-event interference, addressing event entanglement.\\
Given a pretrained text-to-video generator $G_{\theta_0}$, OctoPhys fine-tunes LoRA adapters via a novel objective while keeping the pretrained generator weights frozen. We denote the resulting adapted generator as $G_\theta$, which produces $\hat{x}=G_\theta(\xi,c)$, where $\xi$ denotes the initial noise and $c$ the text prompt. \\
To promote event separation, our formulation penalizes directional overlap between independent event groups, while event-conditioned alignment promotes complete and physically plausible event dynamics.\\
Let $\mathcal{D}$ denote a dataset of training examples $(x,c,\mathcal{C})$, where $x$ is a video containing $E$ co-occurring physical events, $c$ is a caption describing all events present in the video, and $\mathcal{C}=\{c_e\}_{e=1}^{E}$ contains individual descriptions of the $E$ event groups. Each $c_e$ describes a physical process together with its causally connected consequences.\\
OctoPhys addresses these requirements with two complementary objectives: event-conditioned V-JEPA~2 alignment promotes complete and physically plausible event dynamics (Sec.~\ref{sec:local_alignment}), while event orthogonality promotes separation between independent events (Sec.~\ref{sec:orthogonality}). We combine both with the standard flow-matching objective to train LoRA adapters. At inference, OctoPhys requires only the text prompt. We first describe event-conditioned alignment, followed by orthogonality adaptation and the combined training objective, and conclude with dataset construction.
\subsection{Event-Conditioned Physical Alignment}
\label{sec:local_alignment}
Our first objective encourages the generator to retain the spatiotemporal structure of the training video under each event description. Aligning features only under the full caption provides supervision at the scene level, but does not separately constrain individual events. As a result, prominent scene dynamics may dominate while smaller or localized processes remain weakly represented or omitted. For example, global alignment may capture falling leaves spread across a scene while failing to preserve the motion of a ball rolling down a ramp (Fig.~\ref{fig:ablation}). We therefore apply relational alignment separately under each event caption. Our ablation in Table~\ref{tab:jepa_alignment} supports this design, with Local Alignment substantially outperforming Global Alignment.\\
For each event caption $c_e\in\mathcal{C}$, we extract the generator features at transformer block $\ell$,
\begin{equation}
    h_e = h_\theta^{(\ell)}(z_t,t,c_e)
    \in\mathbb{R}^{N\times D}.
\end{equation}
We use the same noisy latent $z_t$ and noise level $t$ across event captions so that only the conditioning changes. A frozen V-JEPA~2 encoder~\cite{assran2025v} extracts features from the complete clean training video $x$. The same V-JEPA~2 target is shared across event-conditioned branches, while the individual event captions determine the generator representations being aligned. We spatially resize and temporally align the teacher features to the generator token grid, yielding
\[
\phi\in\mathbb{R}^{N\times D_\phi}.
\]
Because the generator and V-JEPA~2 occupy different feature spaces, we align their normalized Gram matrices rather than directly matching feature vectors:
\begin{equation}
    S^{\theta,e}_{ij}
    =
    \frac{h_{e,i}^{\top}h_{e,j}}
    {\|h_{e,i}\|_2\,\|h_{e,j}\|_2},
    \qquad
    S^\phi_{ij}
    =
    \frac{\phi_i^{\top}\phi_j}
    {\|\phi_i\|_2\,\|\phi_j\|_2}.
\end{equation}
These matrices capture pairwise token relations, with within-frame entries reflecting spatial structure and cross-frame entries reflecting temporal structure. We define the alignment loss as
\begin{equation}
    \mathcal{L}_{\mathrm{align}}
    =
    \frac{1}{EN^2}
    \sum_{e=1}^{E}
    \sum_{i,j=1}^{N}
    \max\!\left(
        \bigl|S^{\theta,e}_{ij}-S^\phi_{ij}\bigr|-\tau,\,0
    \right),
    \label{eq:local_align}
\end{equation}
where $\tau\geq0$ allows small differences in token similarity.\\
This objective preserves spatiotemporal relations under each event caption without requiring identical feature representations, complementing orthogonality, which separately reduces interference between independent events.
\subsection{Event Orthogonality Adaptation}
\label{sec:orthogonality}
Event-conditioned alignment provides structural supervision for individual events, but does not explicitly prevent interference between independent events. In our running example, the model may represent smoke and dripping honey individually yet still associate the smoke with the spoon when both occur together. We therefore reduce such interference by separating their associated \emph{feature changes}.\\
Consider a scene with $E$ concurrent physical events described by the full caption $c$. For each physical event $e$, let $c_{-e}$ describe the scene with event $e$ omitted and all remaining events retained. Let
$h(q)=h_\theta^{(\ell)}(z_t,t,q)\in\mathbb{R}^{N\times D}$
denote the generator's video-token features read from transformer block $\ell$ under caption $q$. We use this block as a feature probe and study the choice of $\ell$ in Sec.2 of the Supplementary Materials . Here $z_t$ is the noisy video latent, $t$ is the noise level, $N=THW$ is the number of spatiotemporal tokens, and $D$ is the feature dimension. Holding $z_t$, $t$, and $\ell$ fixed across captions, we define
\begin{equation}
    m_e = h(c)-h(c_{-e}), \qquad e=1,\ldots,E.
    \label{eq:push}
\end{equation}
We call $m_e$ the \emph{event-conditioned feature difference} for physical event $e$. This difference isolates and highlights the feature changes associated with that event in the shared representation. For two event groups $A$ and $B$, the complement captions reduce to $c_{-A}=c_B$ and $c_{-B}=c_A$, yielding $m_A=h(c)-h(c_B)$ and $m_B=h(c)-h(c_A)$.\\
We hypothesize that physically independent events can interfere when their associated feature changes occupy similar directions in the generator's hidden representation. Such overlap can cause the dynamics of one event to affect another, as illustrated in Figs.~\ref{fig:teaser} and~\ref{fig:motivation}. We therefore encourage independent events to produce distinct feature directions at shared spatiotemporal tokens, without requiring them to occupy separate spatial regions. Let $\mathcal{P}$ be the set of unordered pairs of event groups annotated as physically independent. For a pair $(i,j)\in\mathcal{P}$, let $m_i^{(k)}$ and $m_j^{(k)}$ denote their event-conditioned feature differences at the same spatiotemporal token $k$. Their directional overlap is given by the normalized squared projection
\begin{equation}
    \frac{
        \left\|
        \operatorname{proj}_{m_i^{(k)}} m_j^{(k)}
        \right\|_2^2
    }{
        \left\|m_j^{(k)}\right\|_2^2
    }
    =
    \cos^2\!\left(m_i^{(k)},m_j^{(k)}\right).
    \label{eq:projection_overlap}
\end{equation}
This quantity vanishes for orthogonal feature changes and increases as their directions become parallel or antiparallel.\\
For each independent event pair $(i,j)\in\mathcal{P}$, we penalize the absolute cosine similarity between their feature differences using
\begin{equation}
    \mathcal{L}_{ij}
    =
    \sum_k w_{ij}^{(k)}
    \left[
        \max\!\left(
            \left|\cos\!\left(m_i^{(k)},m_j^{(k)}\right)\right|
            - \gamma,\,
            0
        \right)
    \right]^2,
\end{equation}
where $\gamma\geq0$ is a margin on directional overlap. We assign larger weights to tokens where both events produce substantial feature differences. For each token $k$, we define
\begin{equation}
    a_{ij}^{(k)}
    =
    \left\|m_i^{(k)}\right\|_2
    \left\|m_j^{(k)}\right\|_2,
\end{equation}
and normalize across tokens as
\begin{equation}
    w_{ij}^{(k)}
    =
    \frac{a_{ij}^{(k)}}
    {\max\!\left(
        \sum_{k'} a_{ij}^{(k')},
        \epsilon
    \right)},
\end{equation}
where $\epsilon=10^{-12}$ provides numerical stability. Thus, tokens where both events produce larger feature differences contribute more to the pairwise loss. The weights are detached during backpropagation so that they control each token's relative contribution without being directly optimized; tokens for which either event produces no feature change therefore receive zero weight.\\
Finally, the scene-level objective averages the pairwise losses,
\begin{equation}
    \mathcal{L}_{\mathrm{orth}}
    =
    \frac{1}{|\mathcal{P}|}
    \sum_{(i,j)\in\mathcal{P}}
    \mathcal{L}_{ij},
    \label{eq:orth}
\end{equation}
with $\mathcal{L}_{\mathrm{orth}}=0$ when $\mathcal{P}$ is empty. Orthogonality therefore complements event-conditioned alignment by reducing interference between independent events, while alignment encourages each event to be plausibly depicted.
\begin{figure*}[t]
    \centering
    \includegraphics[width=\textwidth]{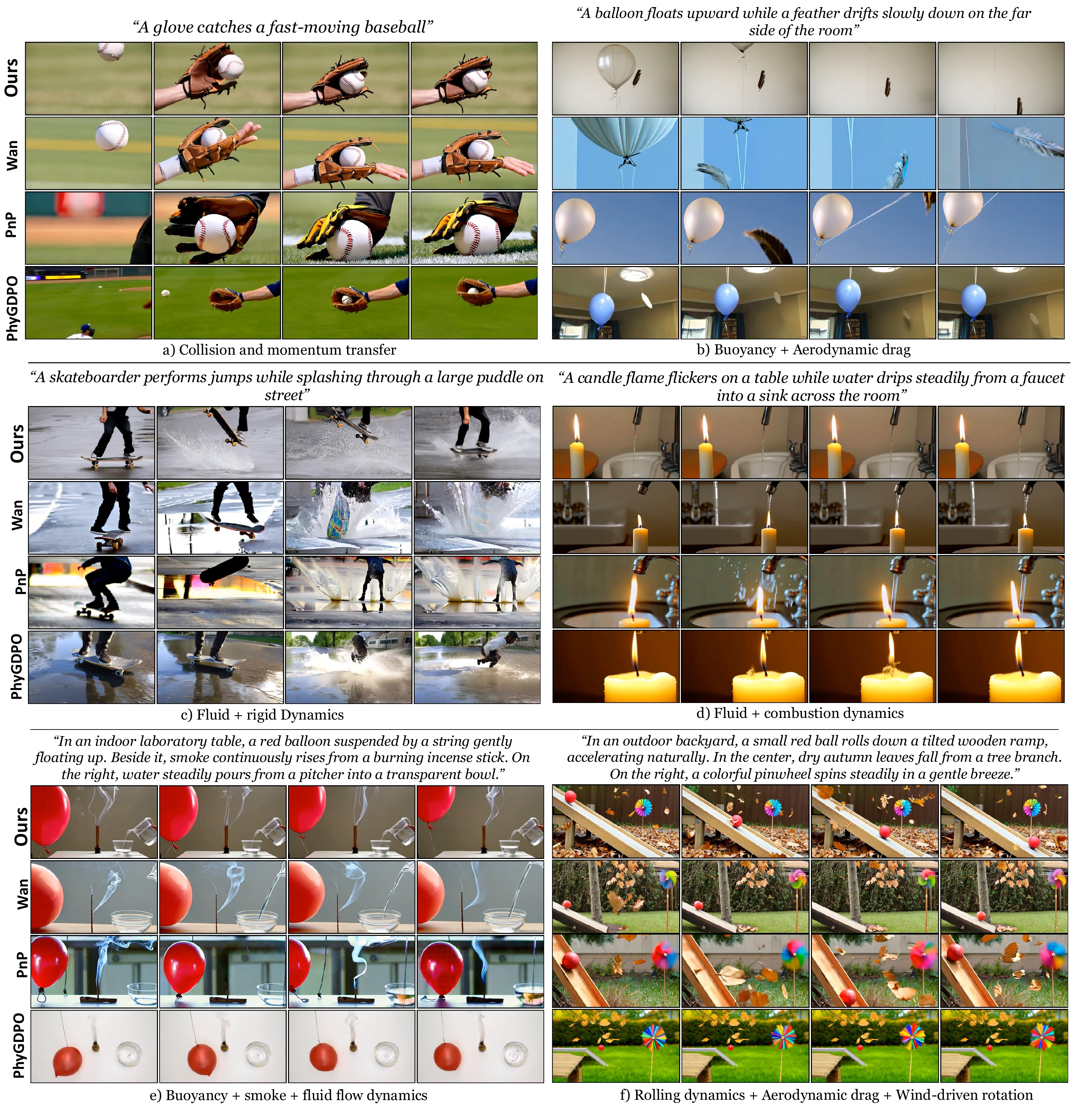}
    \vspace{-1.5em}
    \caption{
        Qualitative examples of physically plausible video generation.
        Each row shows temporally ordered frames illustrating
        interactions governed by distinct physical dynamics.
    }
    \label{fig:qualitative}
    \vspace{-1.5em}
\end{figure*}\\
\textbf{Combined training objective.}
We freeze the pretrained generator and train LoRA~\cite{hu2021lora} adapters on the attention projections $W_Q$, $W_K$, $W_V$, and $W_O$. The final objective combines flow matching with event-conditioned alignment and event orthogonality,
\begin{equation}
\begin{aligned}
    \mathcal{L}
    ={}& \mathcal{L}_{\mathrm{FM}}
    + r(s)(1-t)^2\lambda_{\mathrm{align}}\,
      \mathcal{L}_{\mathrm{align}} \\
    &+ r(s)\lambda_{\mathrm{orth}}\,
      \mathcal{L}_{\mathrm{orth}},
\end{aligned}
\label{eq:total}
\end{equation}
where
$r(s)=\min(s/S_{\mathrm{warm}},1)$
linearly increases the weights of the two auxiliary objectives during the first $S_{\mathrm{warm}}$ training steps. The factor $(1-t)^2$ places greater weight on alignment at lower noise levels, where the generator features contain more reliable video structure. The orthogonality term is applied only to training examples containing two to three independent event groups.
\vspace{-1.4em}
\paragraph{Dataset Construction.}
We identify videos containing multiple co-occurring physical events from their annotated captions using an iterative agentic pipeline. Separate agents detect multi-event examples, extract self-contained local event captions $\mathcal{C}=\{c_e\}_{e=1}^{E}$, and verify that the extracted events are supported by the original caption and video. We further group causally connected physical events into a single event group while retaining physically independent events as separate groups. For example, a hammer striking a nail and causing it to enter a board forms one group, whereas smoke rising from incense and honey dripping from a spoon form two independent groups. This grouping allows orthogonality to be applied only across independent events while preserving within-group causal dependencies. To construct OctoPhysBench, we form an event bank from the extracted local processes and their physics domains, sample plausible combinations of one to three events, and use an LLM to compose them into coherent multi-event prompts. 
\begin{table*}[t]
\centering
\caption{Comprehensive evaluation across VideoPhy2, OctoPhysBench, and VBench. Best results are bolded and second-best results are underlined.}
\vspace{-1em}
\label{tab:main_results}
\small
\setlength{\tabcolsep}{3pt}
\renewcommand{\arraystretch}{1.08}

\begin{tabularx}{0.9\textwidth}{
    @{}l
    *{8}{>{\centering\arraybackslash}X}
    @{}
}
\toprule
 & \multicolumn{3}{c}{\textbf{VideoPhy2}}
 & \multicolumn{3}{c}{\textbf{OctoPhysBench}}
 & \multicolumn{2}{c}{\textbf{VBench}} \\
\cmidrule(l{2pt}r{2pt}){2-4}
\cmidrule(l{2pt}r{2pt}){5-7}
\cmidrule(l{2pt}r{2pt}){8-9}

Method
 & PC$\uparrow$ & SA$\uparrow$ & PC\,\&\,SA$\uparrow$
 & PC$\uparrow$ & SA$\uparrow$ & PC\,\&\,SA$\uparrow$
 & Dyn.$\uparrow$ & App.$\uparrow$ \\
\midrule

Wan2.2
 & 49.5 & 43.60 & 29.1
 & 32.0 & 19.7 & 12.2
 & 0.808 & \underline{0.573} \\

PnP
 & 52.8 & 45.9 & 28.3
 & 34.0 & 21.0 & \underline{13.5}
 & \underline{0.880} & 0.495 \\

VideoREPA
 & 62.2 & 52.9 & \underline{43.8}
 & 31.2 & \underline{25.3} & 11.0
 & 0.868 & 0.561 \\

PhyT2V
 & 57.0 & \underline{53.6} & 33.0
 & 20.3 & 15.0 & 12.0
 & 0.867 & 0.496 \\

CogVideoX
 & 20.1 & 25.4 & 13.0
 & 15.0 & 9.0 & 2.5
 & 0.802 & 0.403 \\

PhyGDPO
 & \underline{63.7} & 47.1 & 37.2
 & \underline{36.5} & 17.5 & 7.5
 & 0.870 & 0.540 \\

\midrule
\rowcolor{oursblue}
Ours
 & \textbf{64.1} & \textbf{61.5} & \textbf{47.8}
 & \textbf{41.5} & \textbf{36.7} & \textbf{26.0}
 & \textbf{0.886} & \textbf{0.574} \\

\bottomrule
\end{tabularx}
\vspace{-1.5em}
\end{table*}

\section{Experiments}

\textbf{Implementation details.}
We build OctoPhys on Wan2.2-TI2V-5B~\cite{wan2025wan}, adapted with LoRA~\cite{hu2021lora} (rank $128$, $\alpha{=}64$) over frozen weights. Alignment distills relations from a frozen V-JEPA~2 Large teacher~\cite{assran2025v} at layer $14$, $\ell=14$, ($\lambda_{\mathrm{align}}{=}0.1$, $\tau{=}0.1$), while orthogonality is applied with $\lambda_{\mathrm{orth}}{=}0.1$ and margin $0$. We fine-tune on a combination of WISA~\cite{wang2025wisa} and OpenVid-1M \cite{nan2025openvid} datasets that have two or more concurrent events using AdamW (lr $1\mathrm{e}{-}4$), bf16, and effective batch $64$ on $4$ Nvidia L40 GPUs. Videos are generated at $832\times480$, $81$ frames, $50$ steps, CFG $5.0$. Unless otherwise stated, results are evaluated with 2500-step checkpoints. We compare against the base Wan2.2~\cite{wan2025wan}, Predict and Perturb (PnP) \cite{jang2026self}, VideoREPA~\cite{zhang2025videorepa}, PhyT2V~\cite{xue2025phyt2v}, CogVideoX~\cite{yang2024cogvideox}, and PhyGDPO~\cite{cai2025phygdpo}. For Wan2.2-based methods, we match the base model, LoRA configuration, and sampling settings where applicable. 

\subsection{Qualitative comparison.}
Figure~\ref{fig:qualitative} compares OctoPhys with its
base model Wan~2.2~5B~\cite{wan2025wan}, Predict and
Perturb (PnP)~\cite{jang2026self}, and
PhyGDPO~\cite{cai2025phygdpo}. PnP refines the video
latent during denoising, while PhyGDPO uses preference
optimization to train an adapter on a pretrained video
generator. The figure spans a single physical event,
interacting and independent pairs of events, and scenes
with three concurrent processes.\\
The baseball catch (Figure~\ref{fig:qualitative}, \textbf{a}) in the top left shows a single event
with a clear sequence of approach, contact, and capture.
In the OctoPhys sequence, the ball approaches the glove,
enters it, and remains held as the glove closes. The
skateboarder (Figure~\ref{fig:qualitative}, \textbf{c}) illustrates a more
complex interaction between a rigid body and a fluid.
OctoPhys keeps the board visible through the jump and
shows water spraying outward near the board. In several
baseline frames, a large splash obscures the board and
makes it difficult to see how the splash follows from
its motion. We attribute the clearer board and water
interaction in part to local V-JEPA~2 alignment, which
supervises the visual dynamics associated with the
event description.
The balloon and feather and the candle and sink examples (Figure~\ref{fig:qualitative}, \textbf{b, d})
illustrate interference between independent events.
In the top right, PnP depicts the feather as if it were
tethered to the balloon. OctoPhys depicts the balloon
rising while the feather drifts downward, preserving
their different directions of motion.
In the middle right, Wan and PnP place the flame
directly beneath the faucet, visually linking the water
and flame, while PhyGDPO omits the visible water stream.
OctoPhys shows water falling into the sink as the candle
continues to burn nearby. We attribute the improved
separation in these examples in part to the
orthogonality objective, which reduces directional
overlap between the feature changes associated with
independent events. The bottom row illustrates how the models handle three
concurrent processes. In the laboratory scene, (Figure~\ref{fig:qualitative}, \textbf{e}), OctoPhys
shows the balloon rising as smoke curls upward from
the incense and water pours into the bowl. Wan and PnP
show little upward motion of the balloon, and PhyGDPO
shows little balloon motion and no visible water
stream. In the garden scene, (Figure~\ref{fig:qualitative}, \textbf{f}), OctoPhys depicts the ball
rolling down the ramp, leaves fluttering as they fall,
and the pinwheel rotating in the breeze, while other methods fail to depict a plausible rolling motion: the ball often rolling upward against the gravity or not rolling at all in PhyGDPO case where it is falling as a leaf. We attribute the improved event coverage in these examples in part
to local V-JEPA~2 alignment, which grounds the features
conditioned on each event description in the training
video even when several processes occur in the same
scene. 
\vspace{-1em}
\subsection{Quantitative comparison.}
Table~\ref{tab:main_results} reports physical commonsense (PC),
semantic alignment (SA), and their joint PC\&SA score,
evaluated using the VideoPhy2 evaluator~\cite{bansal2025videophy}
for VideoPhy2 and Gemini Flash~\cite{team2024gemini}
for OctoPhysBench. Ratings are normalized from a 1--5
to a 0--100 scale. On VideoPhy2, OctoPhys achieves the strongest overall performance, leading all methods in PC, SA, and joint PC\&SA. The improvement in the joint metric indicates that OctoPhys more consistently generates videos that are both physically plausible and semantically aligned. On OctoPhysBench, comprising 300 multi-event evaluation prompts, the gains are more apparent, with OctoPhys achieving the highest PC, SA, and joint PC\&SA scores, supporting the benefit of explicitly modeling event completeness and separation in multi-event settings. We additionally report VBench quality metrics to verify that these gains do not come at the cost of general video quality. The Dynamics score averages dynamic degree, motion smoothness, subject consistency, and background consistency (Dyn. in Tab. \ref{tab:main_results}), while Appearance averages imaging and aesthetic quality (App. in Tab. \ref{tab:main_results}). OctoPhys achieves the strongest scores on both aggregates, indicating that improved physical behavior does not degrade general motion or visual quality. Table~\ref{tab:physics_iq} provides a complementary evaluation under Physics-IQ. OctoPhys achieves the best overall score and leads in spatial IoU, weighted spatial IoU, and MSE, while ranking second in spatiotemporal IoU. Together, these results show improvements across both judge-based physical and semantic evaluation and reference-based motion metrics.
\begin{table}[t]
\centering
\caption{Evaluation on Physics-IQ, with best results bolded and second-best results underlined.}
\label{tab:physics_iq}
\vspace{-1em}
\small
\setlength{\tabcolsep}{3.2pt}
\renewcommand{\arraystretch}{1.08}

\begin{tabular}{l|ccccc}
\toprule
& \multicolumn{5}{c}{\textbf{Physics-IQ}} \\
\cmidrule(lr){2-6}
\textbf{Method}
& \textbf{S-IoU$\uparrow$}
& \textbf{ST-IoU$\uparrow$}
& \textbf{W-SIoU$\uparrow$}
& \textbf{MSE$\downarrow$}
& \textbf{Score$\uparrow$} \\
\midrule

Wan2.2     & 16.40 & 20.02 & 10.90 & 1.88 & 12.30 \\
PnP        & 17.62 & 8.99  & 7.73  & 1.88 & 9.05 \\
VideoREPA  & \underline{18.61} & 16.42 & \underline{12.90} 
           & \underline{1.81} & 12.43 \\
PhyGDPO    & 16.70 & \textbf{21.20} & 11.90 
           & 1.90 & \underline{13.20} \\

\textbf{Ours}
&\textbf{ 20.56}
& \underline{20.91}
& \textbf{13.92}
& \textbf{1.80}
& \textbf{13.76} \\

\bottomrule
\end{tabular}
\vspace{-1em}
\end{table}

\begin{table}[t]
  \centering
  \caption{Human evaluation results across different methods. Computed metrics are Physical Commonsense, Semantic Alignment, Event Depiction.}
  \label{tab:human_eval}
  \begin{tabular}{lcccc}
    \toprule
    Method & PC $\uparrow$ & SA $\uparrow$ & Event$\uparrow$ & Overall$\uparrow$ \\
    \midrule
    Wan2.2              & 3.05 & 3.08 & 3.23 & 3.12 \\
    PnP   & 3.05 & 3.09 & 3.27 & 3.14 \\
    PhyGDPO             & 2.72 & 2.76 & 2.88 & 2.79 \\
    \textbf{OctoPhys} & \textbf{3.86} & \textbf{3.71} & \textbf{3.94} & \textbf{3.84} \\
    \bottomrule
  \end{tabular}
  \vspace{-1.5em}
\end{table}

\subsection{Human Evaluation}
To complement the automatic metrics, we conduct a blind human study on ten prompts containing multi-event physical scenes. We compare OctoPhys with Wan2.2, PnP, and PhyGDPO. For each clip, 50 participants provide 1--5 ratings for physical commonsense (PC), semantic alignment (SA), and faithful depiction of the individual events in the prompt (Event), and overall score is computed as the arithmetic mean
of PC, SA, and Event. As shown in Table~\ref{tab:human_eval}, OctoPhys receives the highest ratings across all three criteria and achieves the strongest overall score. The largest improvement is observed in physical commonsense, while event depiction receives the highest absolute rating, suggesting that OctoPhys better preserves physically plausible dynamics while faithfully representing the requested events. This pattern is consistent with the intended role of OctoPhys, whose benefits are most pronounced when several physical events must be represented simultaneously.

\section{Ablation Studies}

\begin{figure}[t]
    \centering
    \includegraphics[width=0.96\columnwidth]{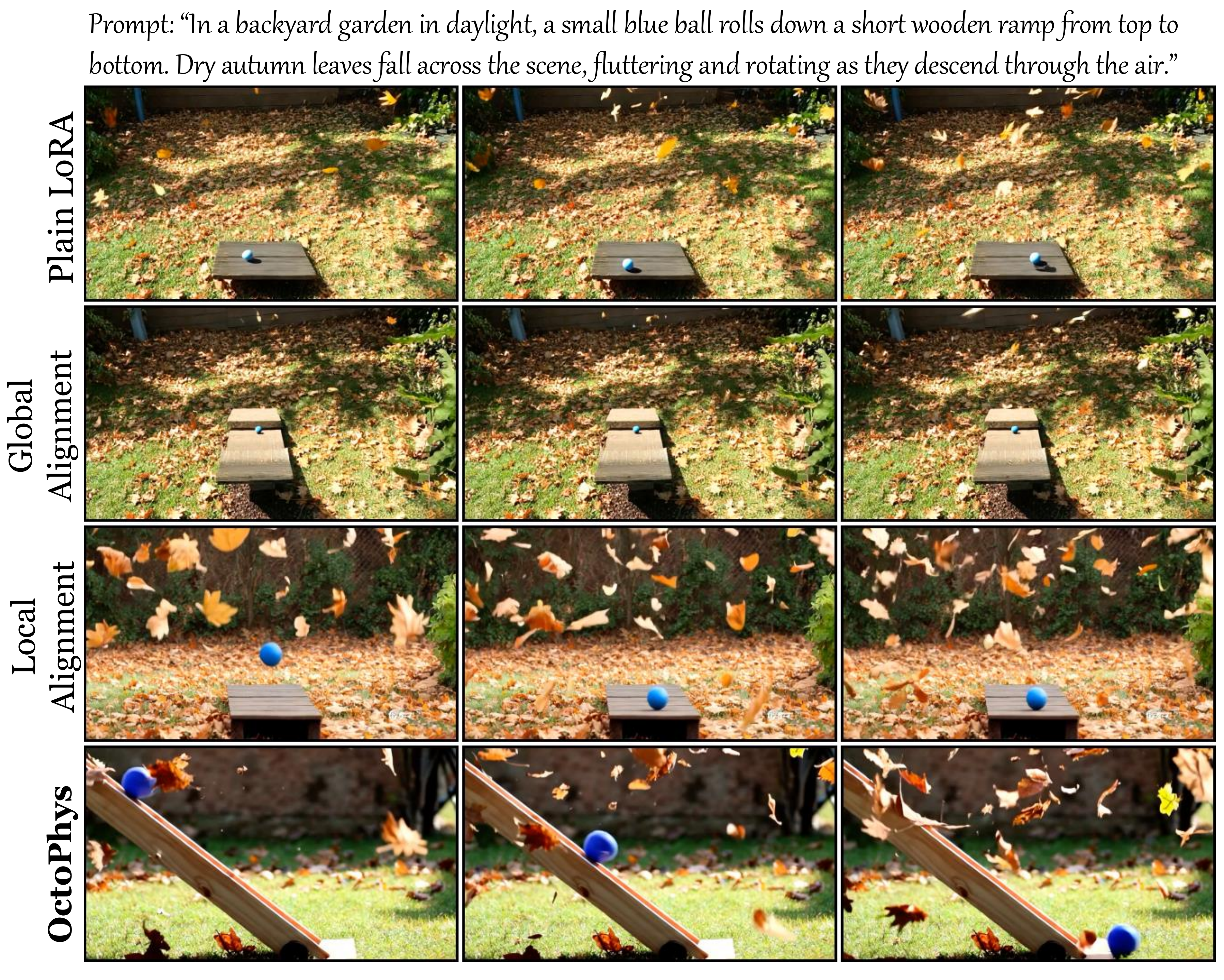}
    \vspace{-0.8em}
    \caption{\textbf{Qualitative component ablation.} Local Alignment, Plain LoRA, and global alignment directly cannot model the distinct dynamics of the angled rolling and vertical falling leaves.}
    \label{fig:ablation}
    \vspace{-1.7em}
\end{figure}

\begin{table}[t]
\centering
\caption{Comparison of embedding alignment backbones
on VideoPhy2 and OctoPhysBench.}
\vspace{-1em}
\label{tab:alignment_backbones}
\small
\setlength{\tabcolsep}{2pt}
\renewcommand{\arraystretch}{1.08}
\begin{tabularx}{\columnwidth}{
    @{}l *{6}{>{\centering\arraybackslash}X}@{}
}
\toprule
& \multicolumn{3}{c}{\textbf{VideoPhy2}}
& \multicolumn{3}{c}{\textbf{OctoPhysBench}} \\
\cmidrule(lr){2-4}\cmidrule(l){5-7}
Backbone
& PC$\uparrow$ & SA$\uparrow$ & PC\&SA$\uparrow$
& PC$\uparrow$ & SA$\uparrow$ & PC\&SA$\uparrow$ \\
\midrule
V-JEPA~2     & \textbf{58.5} & \textbf{63.2} & \textbf{43.8}& \textbf{34.5} & \textbf{35.5} & \textbf{15.5} \\
VideoMAE~V2  & 54.5& 57.9 & 36.8 & 31.5 & 26.5 & 10.5 \\
DINOv2       & 52.2 & 58.9 & 35.5 & 32.5 & 25.0 & 11.5 \\
InternVideo2 & 52.4 & 52.9 & 36.0 & 28.5 & 27.0 & 8.5 \\
\bottomrule
\end{tabularx}
\vspace{-1em}
\end{table}
\textbf{Ablation on alignment encoders.}
We compare four encoders as sources of feature targets for event-conditioned alignment: V-JEPA~2~\cite{assran2025v}, VideoMAE~V2~\cite{wang2023videomae}, DINOv2~\cite{oquab2023dinov2}, and InternVideo2~\cite{wang2024internvideo2}. All encoder ablations are evaluated from a 1500 step checkpoint under a common training setting. As shown in Table~\ref{tab:alignment_backbones}, V-JEPA~2 performs best across all reported metrics on both benchmarks. The advantage is especially pronounced on OctoPhysBench, where it achieves the strongest joint PC\&SA score and substantially higher semantic alignment than the alternative encoders. This suggests that V-JEPA~2 provides more suitable spatiotemporal supervision for preserving the dynamics of individual events, supporting its use in our event-conditioned alignment objective.\\
\textbf{Ablation on individual components.}
\begin{table}[t]
\centering

\resizebox{\columnwidth}{!}{%
\begin{tabular}{l|ccc|ccc}
\toprule
& \multicolumn{3}{c|}{\textbf{VideoPhy2}}
& \multicolumn{3}{c}{\textbf{OctoPhysBench}} \\
\cmidrule(lr){2-4} \cmidrule(lr){5-7}
\textbf{Method}
& \textbf{PC$\uparrow$}
& \textbf{SA$\uparrow$}
& \textbf{PC\&SA$\uparrow$}
& \textbf{PC$\uparrow$}
& \textbf{SA$\uparrow$}
& \textbf{PC\&SA$\uparrow$} \\
\midrule

Plain LoRA
& 52.5 & 51.8 & 33.4
& 30.0 & 23.5 & 11.0\\

Global Alignment
& 57.2 & 53.9 & 38.5
& 29.5 & 24.5 & 9.5 \\

Orthogonality
& 55.8 & 37.7 & 29.1
& 30.5 & 19.0 & 9.0\\

Local Alignment
& 63.1 & 54.2 & 41.1
& 37.5 & 27.0 & 15.0 \\

\textbf{Ours}
& \textbf{64.1} & \textbf{61.5} & \textbf{47.8}
& \textbf{41.5} & \textbf{36.7} & \textbf{26.0} \\
\bottomrule
\end{tabular}%
}

\caption{Comparison of different LoRA and JEPA alignment strategies on VideoPhy2 and OctoPhysBench.}
\label{tab:jepa_alignment}
\vspace{-1.4em}

\end{table}
Table~\ref{tab:jepa_alignment} isolates the contribution of each component. We refer to our event-conditioned alignment as \emph{Local Alignment}, in contrast to \emph{Global Alignment}, which aligns features under the global caption. Global Alignment improves performance on VideoPhy2 but does not transfer to the more compositional OctoPhysBench setting, whereas Local Alignment improves both benchmarks, supporting the benefit of supervising individual events separately. Orthogonality alone is insufficient and substantially reduces semantic alignment, indicating that separating event representations without grounding their dynamics can distort the requested content. The OctoPhys objective achieves the strongest results, showing that event-conditioned alignment and orthogonality are complementary. Figure~\ref{fig:ablation} further illustrates this behavior. \textit{Plain LoRA} struggles with the rolling dynamics, moving the ball in circles, while \textit{Global Alignment} primarily captures the falling leaves and produces little meaningful ball motion. \textit{Local Alignment} adds motion dynamics to objects, but the ball follows a downward motion similar to the leaves rather than rolling along the ramp, suggesting interference between their dynamics. OctoPhys resolves this failure: the ball follows the ramp while the leaves fall independently, demonstrating clearer separation. 

\vspace{-10pt}
\section{Conclusion}
In this paper, we introduced OctoPhys, a framework for physically plausible video generation in scenes containing multiple concurrent events. Our approach combines event-conditioned V-JEPA~2 alignment, which encourages the faithful depiction of individual event dynamics, with selective orthogonality, which reduces interference between physically independent events. Together, these objectives improve both event completeness and separation, addressing common failures such as event omission and unintended coupling between distinct physical processes. Across multiple benchmarks and human evaluations, OctoPhys consistently improves physical plausibility and semantic alignment while maintaining overall video quality. These results highlight the importance of explicitly modeling individual event dynamics and their interactions when extending video generators toward more reliable representations of complex physical scenes.
\vspace{-2pt}
\section*{Acknowledgments}
This work is supported by National Science Foundation under Grant No. 2543524 and a Qualcomm Gift.

\newpage
\clearpage
\section*{Limitations and Broader Impact}
OctoPhys improves physical plausibility and reduces interference between concurrent events, but several limitations remain. First, the method is sensitive to ambiguous motion descriptions. For example, ``a coin spirals on a table'' may be interpreted as horizontal circular motion rather than rotation about a vertical axis; more precise descriptions can reduce this ambiguity.\\
More physically plausible video generation can benefit embodied AI, robotics, simulation, and synthetic dataset development. In particular, videos with more coherent object interactions and event dynamics may provide useful training or evaluation data for models learning motion and physical reasoning, while enabling controlled generation of diverse or underrepresented physical scenarios. At the same time, increased physical and visual realism may make fabricated or misleading footage more convincing, raising concerns around misuse and the trustworthiness of generated visual content.
\raggedbottom
{
    \small
    \bibliographystyle{ieeenat_fullname}
    \bibliography{main}
}
\clearpage
\setcounter{page}{1}
\maketitlesupplementary

\setcounter{section}{0}

\section*{Table of Contents}
\addcontentsline{toc}{section}{Supplementary Material Table of Contents}
\startcontents[appendix]
\printcontents[appendix]{l}{1}{\setcounter{tocdepth}{2}}


\section{Ablation on Regularization Weights}
We examine the trade-off between alignment ($w_a$) and
orthogonality ($w_o$) by varying the weights of both terms and
evaluating three configurations: orthogonality-dominant
$(0.18,0.02)$, balanced $(0.10,0.10)$, and
alignment-dominant $(0.02,0.18)$.
All settings use LoRA adaptation of Wan2.2-TI2V-5B
with regularization at DiT block 14 for $1500$ steps with batch size of $8$.
We evaluate physical plausibility (PC), semantic alignment
(SA), and PC \& SA on VideoPhy2 and OctoPhysBench.\\
As shown in Table~\ref{tab:weight-ablation},
increasing the alignment weight improves PC on both
benchmarks, suggesting that stronger event-conditioned
supervision better preserves the physical dynamics
of individual events. However, when alignment dominates,
the weaker orthogonality constraint may allow
independent event representations to remain overlapping,
potentially leading to cross-event interference and
reduced semantic adherence.
Conversely, the orthogonality-dominant setting
provides stronger separation between independent
events but weaker supervision of their physical
dynamics, resulting in lower PC and joint success.
The balanced setting achieves the highest SA on both
benchmarks, suggesting that event separation is most
effective when accompanied by sufficient physical
alignment. It also achieves the highest joint success
on VideoPhy2 ($39.1$) and ties for the best on
OctoPhysBench ($18.5$).
These results highlight the importance of balancing
event-level physical supervision with representation
separation, motivating our default choice of
$(w_o,w_a)=(0.10,0.10)$.

\begin{table}[t]
\centering
\caption{Effect of orthogonality and alignment loss weights. PC: physical plausibility;
SA: semantic adherence; Both: joint success.}
\label{tab:weight-ablation}
\setlength{\tabcolsep}{3pt}
\small
\begin{tabular}{l ccc ccc}
\toprule
& \multicolumn{3}{c}{VideoPhy2}
& \multicolumn{3}{c}{OctoPhysBench} \\
\cmidrule(lr){2-4}\cmidrule(lr){5-7}
$(w_o,w_a)$ & PC & SA & Both & PC & SA & Both \\
\midrule
(0.18, 0.02) & 55.2 & 56.2 & 32.8 & 31.5 & 27.0 & 16.5 \\
(0.10, 0.10) & 59.2 & \textbf{56.9} & \textbf{39.1} & 33.5 & \textbf{27.5} & \textbf{18.5} \\
(0.02, 0.18) & \textbf{61.5} & 51.2 & 38.5 & \textbf{34.0} & 22.5 & \textbf{18.5} \\
\bottomrule
\end{tabular}
\vspace{-2mm}
\end{table}
\section{Ablation on DiT Layers}
\label{sec:layers}
We examine the effect of feature probing
at different DiT blocks $\ell\in\{8,14,24,29\}$, keeping other variables constant and training for
$2{,}000$ steps. We evaluate physical plausibility (PC),
semantic alignment (SA), and joint success (Both) on
VideoPhy2 and OctoPhysBench.\\
As shown in Table~\ref{tab:layer-ablation},
probing earlier layers ($\ell=8$) generally yields
weaker performance, suggesting that their intermediate
features provide less informative spatiotemporal
representations for event-level supervision.
Moving to deeper layers improves physical plausibility,
with $\ell=29$ achieving the highest PC on both benchmarks.
This may reflect the greater influence of deeper
representations on the generated event dynamics.
However, deeper probing does not consistently improve
semantic adherence, suggesting that stronger physical
supervision does not necessarily preserve the correspondence
between individual events and their descriptions.
Intermediate layers ($\ell=14,24$) provide a more
balanced trade-off, with layer 14 achieving the highest
SA on VideoPhy2 and layer 24 achieving the highest
SA and joint success on OctoPhysBench.
Overall, performance remains competitive across
layers 14--29, indicating moderate sensitivity
to the probing location.
We adopt $\ell=14$ as our default, which provides
strong semantic adherence and competitive joint
performance across both benchmarks.

\begin{table}[t]
  \centering
  \caption{Effect of the DiT layer at which the alignment and orthogonality
  objectives are applied (Wan2.2-5B, 30 blocks; all at $w_{\text{orth}}{=}w_{\text{align}}{=}0.1$,
  2000 steps). PC = physical plausibility, SA = semantic adherence, Both = passes both.}
  \label{tab:layer-ablation}
  \begin{tabular}{l ccc ccc}
  \toprule
  & \multicolumn{3}{c}{VideoPhy2} & \multicolumn{3}{c}{OctoPhysBench} \\
  \cmidrule(lr){2-4}\cmidrule(lr){5-7}
  Layer $\ell$ & PC & SA & Both & PC & SA & Both \\
  \midrule
  8  & 55.9 & 51.5 & 35.5 & 34.5 & 29.5 & 21.5 \\
  14 & 61.2 & \textbf{56.9} & 41.1 & 38.5 & 31.7 & 23.0 \\
  24 & 62.2 & 56.2 & 40.1 & 37.5 & \textbf{33.0} & \textbf{24.5} \\
  29 & \textbf{66.6} & 55.9 & \textbf{42.1} & \textbf{39.3} & 31.8 & 22.4 \\
  \bottomrule
  \end{tabular}
  \end{table}

\section{Event Disentanglement Analysis}
\label{sec:disentanglement}
We further investigate the relationship between
event feature overlap and multi-event generation
failures, and examine how our alignment and
orthogonality objectives affect event representations
and generation quality. We first analyze whether
feature overlap is associated with unsuccessful
joint event generation, then evaluate the
complementary contributions of our two objectives
in reducing interference and improving physical
plausibility.
\subsection{Feature Overlap and Multi-Event Generation Success}
\label{sec:overlap_interference}
Our orthogonality objective is motivated by the hypothesis
that overlapping feature-change directions of independent
events contribute to interference during generation.
When two events induce similar changes in the generator's
hidden representation, their distinct physical behaviors
may become difficult to preserve when generated concurrently.
Such interference may cause one event to be omitted or
its dynamics to become coupled with those of another event.
To investigate this relationship, we select 200 prompts
spanning a range of feature overlaps
($|\cos|\in[0.34,0.88]$) and generate videos using
the base Wan2.2 model.
Gemini Flash 3 evaluates the presence of each
requested event independently, with joint event
presence requiring both events to be depicted.\\

\begin{figure}[t]
  \centering
  \includegraphics[width=\linewidth]{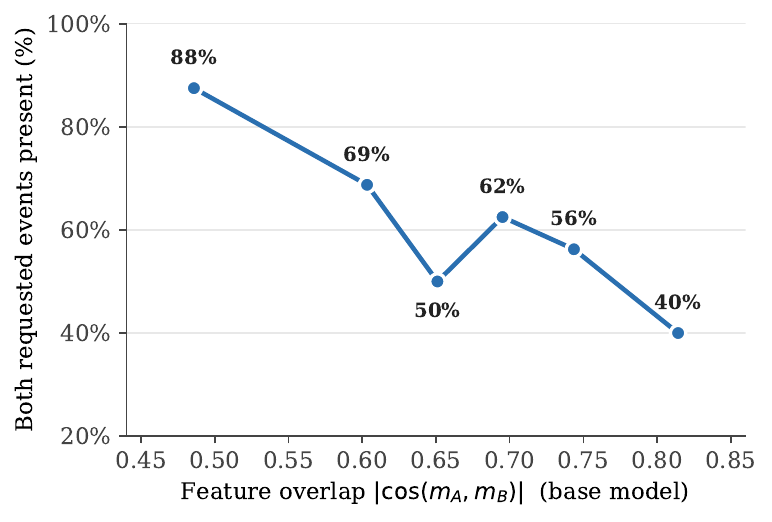}
\caption{\textbf{Feature overlap and joint event presence.}
Fraction of base-model videos depicting both requested
events across feature-overlap bins ($n=200$).
Higher feature overlap is associated with lower joint
event presence.}

  \label{fig:entanglement}
\end{figure}

As shown in Fig.~\ref{fig:entanglement}, joint event presence generally
decreases as feature overlap increases,
dropping from $88\%$ in the lowest-overlap bin to
$40\%$ in the highest.
This trend suggests that events with more overlapping
feature-change directions are less likely to be
successfully represented together.
In particular, when independent events share similar
feature directions, the generator may fail to preserve
both processes distinctly, resulting in event omission
or interference between their dynamics.
Although the relationship is not strictly monotonic,
the overall negative association provides empirical
support for feature overlap as an indicator of
multi-event generation failures.
This observation motivates our orthogonality objective,
which explicitly discourages directional overlap
between independent event representations to reduce
potential interference during generation.
\begin{table}[t]
\centering
\caption{Effect of alignment and orthogonality on
200 multi-event prompts. PC: physical correctness;
SA: semantic adherence.}
\label{tab:objective-ablation}
\setlength{\tabcolsep}{4pt}
\small
\begin{tabular}{l ccccc}
\toprule
Method & $\lambda_a$ & $\lambda_o$
& $|\cos|\downarrow$ & PC$\uparrow$ & SA$\uparrow$ \\
\midrule
Base Wan2.2     & 0   & 0   & 0.673 & 34.0 & 86.0 \\
Local Alignment & 0.1 & 0   & 0.672 & 41.0 & 86.6 \\
Full (Ours)     & 0.1 & 0.1 & \textbf{0.093}
                & \textbf{45.0} & \textbf{90.0} \\
\bottomrule
\end{tabular}
\end{table}
\subsection{Complementary Effects of Alignment and Orthogonality}
The main paper (Table~5) provides a controlled ablation
of plain LoRA, alignment-only, orthogonality-only,
and combined objectives. Here, we complement this
analysis by examining event feature overlap on
200 multi-event prompts from test set, comparing the pretrained
Wan2.2 model, event-conditioned alignment alone,
and our full method.
For each variant, we generate 200 multi-event videos
using identical prompts and seeds, evaluating physical
correctness (PC) and semantic alignment (SA). We additionally measure event feature
overlap using the cosine-based probe described in
Section 3.2 in the main paper. 
PC and SA are computed by averaging the evaluator's
ratings across all 200 videos, after normalizing
the original 1--5 scores to a 0--100 scale.\\
As shown in Table~\ref{tab:objective-ablation},
local alignment improves PC from $34.0\%$ to $41.0\%$,
while SA changes only marginally from $86.0\%$ to $86.6\%$.
This indicates improved physical correctness in the
alignment-trained variant, with little change in
semantic adherence or feature overlap.
By aligning spatiotemporal token relations under each
event caption, it encourages more plausible event dynamics
without explicitly constraining interactions between
independent events. Consequently, feature overlap remains
nearly unchanged ($0.673$ to $0.672$), indicating that
improved individual event dynamics do not necessarily
resolve cross-event interference.
Adding orthogonality reduces feature overlap to $0.093$,
accompanied by further improvements in PC ($45.0\%$)
and SA ($90.0\%$). This suggests that discouraging
overlapping feature directions helps preserve the distinct
behaviors of concurrent events while maintaining their
correspondence to the prompt.
Together with the controlled ablations in the main paper
(Table~5), these results support the complementary
contributions of alignment and orthogonality to
multi-event generation.

\section{Training Cost}
Our method fine-tunes only LoRA adapters (rank $128$,
$\alpha=64$) on the attention projections of the frozen
Wan2.2-TI2V-5B backbone, corresponding to $188.7$M
trainable parameters ($\sim$3.8\% of the backbone).
Training in bf16 on a single NVIDIA L40 requires
$16.3$\,GiB of peak GPU memory.
As shown in Table~\ref{tab:train-cost}, compared to
a plain flow-only LoRA under identical training settings,
our alignment and orthogonality objectives incur
a modest $21\%$ increase in training time
($28.5$ vs.\ $23.6$\,s/step) and only $1.3$\,GiB
additional memory. These results demonstrate that
the proposed regularization objectives introduce
limited computational overhead while retaining
parameter-efficient adaptation.

\begin{table}[t]
\centering
\caption{Training cost compared to flow-only LoRA
(bf16, single NVIDIA L40, batch size 8, 2k steps).}
\label{tab:train-cost}
\setlength{\tabcolsep}{4pt}
\small
\begin{tabular}{l ccc}
\toprule
Method & s/step & GPU-hours & Memory (GiB) \\
\midrule
Plain LoRA & 23.6 & 13.1 & 15.0 \\
Ours       & 28.5 & 15.8 & 16.3 \\
\midrule
Overhead   & $+21\%$ & $+2.7$ & $+1.3$ \\
\bottomrule
\end{tabular}
\end{table}

\section{Event Angle Analysis}
\label{sec:sm_angle}
\begin{figure}[t]
\centering
\includegraphics[width=\linewidth]{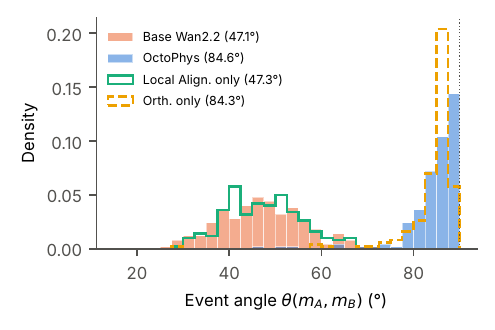}
\caption{\textbf{Distribution of event feature angles.}
Local Alignment produces little change relative
to the base model, whereas Orthogonality alone
and OctoPhys shift the distribution toward
$90^\circ$, indicating reduced feature overlap.}
\label{fig:sm_angle_hist}
\end{figure}

\begin{figure}[t]
\centering
\includegraphics[width=0.75\linewidth]{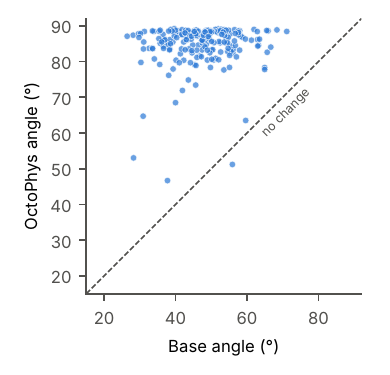}
\caption{\textbf{Paired event angle comparison.}
Each point represents a held-out video evaluated
with the base model and OctoPhys under identical
noised latents. Points above the diagonal indicate
increased event separation; 199 of 200 videos
show improvement.}
\label{fig:sm_angle_scatter}
\end{figure}

We extend the event angle analysis reported in the
main paper to a larger evaluation pool of 200 held-out
multi-event samples to keep the standard sample size across all experiments in these sections.
We evaluate event feature separation on 200 held-out
multi-event videos by measuring the angle
$\theta=\arccos|\cos(m_A,m_B)|$ at DiT block 14.
All model variants are evaluated using identical
noised video latents, allowing matched comparisons
of event representations before and after adaptation.
As shown in Fig.~\ref{fig:sm_angle_hist}, the mean
event angle increases from $47.1^\circ\pm9.0^\circ$
for the base model to $84.6^\circ\pm5.9^\circ$
with OctoPhys, indicating substantially reduced
feature overlap. Local Alignment alone produces
little change ($47.3^\circ$), whereas Orthogonality
alone achieves $84.3^\circ$, comparable to the full
method. This confirms that the orthogonality objective
primarily drives feature separation, while alignment
provides complementary supervision for physical dynamics.
Figure~\ref{fig:sm_angle_scatter} provides a
per-sample comparison of event angles before
and after adaptation, showing that 199 of 200
videos (99.5\%) move toward orthogonality,
with a statistically significant improvement
($p=1.5\times10^{-34}$). This consistency
across samples indicates that the reduction
in feature overlap is not driven by a few outliers.

\section{Dataset Construction}
\subsection{Training Data and Local Caption Construction}
We construct event-level training captions from WISA-80K
and OpenVid-1M using a three-agent LLM annotation pipeline.
First, an Event Detection Agent identifies videos
containing multiple physical activities, determines
the number and physical categories of events present,
and groups them into distinct event categories
based on their physical relationships.
Independent events are retained as separate groups,
while causally connected activities are grouped
together to preserve their physical dependencies.
Videos containing multiple activities are then passed
to a Local Caption Generation Agent, which uses the
original caption, sampled video frames, and grouping
results from the Event Detection Agent to generate a
separate, self-contained caption for each event group,
preserving the physical behavior of its constituent activities.
Finally, a Verification Agent checks whether the
generated captions are consistent with the original
video and accurately describe their corresponding
physical activities. Captions containing unsupported
events or inconsistent descriptions are rejected.
The resulting training examples consist of the
original video, its full-scene caption, and a set
of verified local captions representing the
individual physical activities.
We construct OctoPhysBench from local event captions
extracted from the held-out test split, ensuring
that benchmark examples are separate from the
training data.
We sample combinations of one to three physical events,
including both inter-domain and intra-domain processes,
to capture diverse concurrent physical behaviors.
An LLM filters physically incompatible combinations
and composes the remaining events into coherent
scene-level prompts, ensuring that the individual
processes can plausibly coexist within a shared
setting while preserving their distinct dynamics.

\subsection{Robustness to Annotation LLM Choice}
To assess whether our event decomposition depends on the
choice of annotation LLM, we re-annotate a random $30\%$
subset of multi-event records using three alternative
open-source LLMs and compare their outputs against
Qwen2.5-7B. As shown in Table~\ref{tab:llm-robustness},
event decomposition remains largely consistent across
annotators, with pairwise grouping agreement ranging
from $72.0\%$ to $83.3\%$ and group-count match from
$69.9\%$ to $81.5\%$.
Despite differences in prompt wording (lexical similarity
of $0.38$ to $0.45$), semantic similarity remains high
across all models ($0.873$ to $0.900$).
Phi-4 achieves the strongest agreement across all four
metrics, suggesting that event decomposition is reasonably
robust to the choice of annotation LLM.

\begin{table}[t]
\centering
\caption{Agreement between alternative annotation LLMs
and Qwen2.5-7B on a $30\%$ sample.
Pairwise grouping agreement measures event-pair
co-membership consistency (Rand-index style);
group-count match measures identical group counts.
For textual comparison, group prompts are sorted and
concatenated per record. Lexical similarity uses
\texttt{difflib.SequenceMatcher}, while semantic
similarity uses cosine similarity of
all-MiniLM-L6-v2 embeddings.}
\label{tab:llm-robustness}
\setlength{\tabcolsep}{3pt}
\small
\resizebox{\columnwidth}{!}{%
\begin{tabular}{l cccc}
\toprule
& \multicolumn{2}{c}{Structure}
& \multicolumn{2}{c}{Wording} \\
\cmidrule(lr){2-3}\cmidrule(lr){4-5}
Annotator
& \shortstack{Pairwise grouping\\agreement (\%)}
& \shortstack{Group-count\\match (\%)}
& \shortstack{Lexical\\similarity}
& \shortstack{Semantic\\similarity (cos)} \\
\midrule
Llama-3.1-8B    & 81.5 & 79.9 & 0.42 & 0.891 \\
Mistral-7B-v0.3 & 72.0 & 69.9 & 0.38 & 0.873 \\
Phi-4           & 83.3 & 81.5 & 0.45 & 0.900 \\
\bottomrule
\end{tabular}%
}
\end{table}

\begin{figure*}%
\centering
\includegraphics[width=0.8\textwidth]{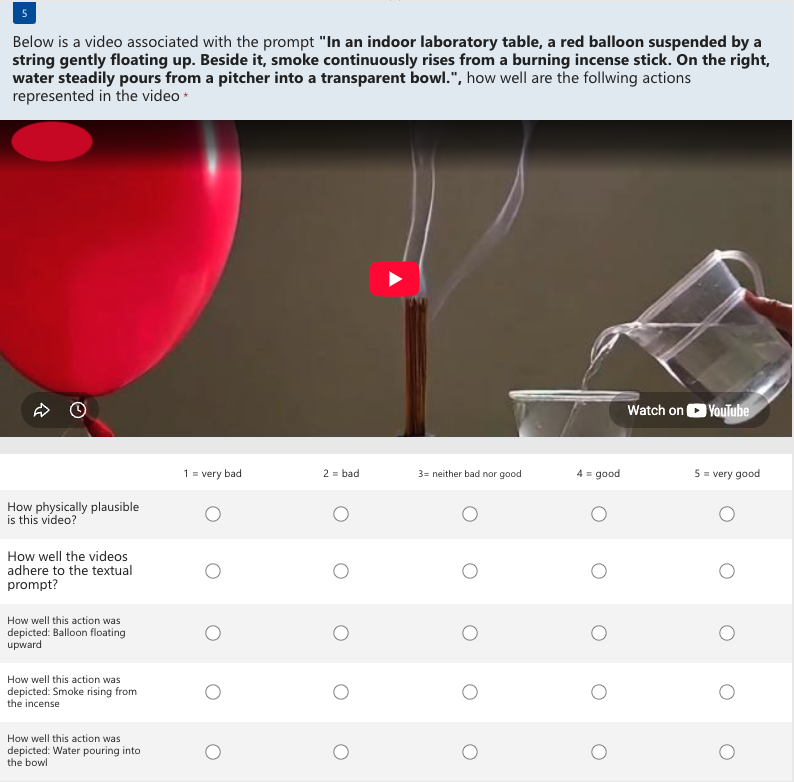}
    \caption{A sample of our user study questions}\vspace{-1em}
\label{fig:user_detail}
\end{figure*}

\section{User Study}
We provide an example of the questionnaire used in our human
evaluation in Fig.~\ref{fig:user_detail}. Participants were
shown a generated video alongside its corresponding text prompt
and asked to rate its physical plausibility (PC), semantic
alignment (SA), and how faithfully each individual physical
event was depicted. Each criterion was evaluated on a
five-point Likert scale, ranging from 1 (very bad) to
5 (very good). For multi-event prompts, participants
rated the depiction of each requested event separately,
allowing us to assess event completeness of individual events in addition to
overall physical and semantic correctness.

\section{Evaluation Prompt}
Tables~\ref{tab:system_prompt_small} and \ref{tab:system_prompt_sa} present the evaluation prompts used
with Gemini Flash 3 for OctoPhysBench.
For VideoPhy2, we use the VideoPhy2 auto-evaluator
with its own prompt template.
\begin{table*}[t]
\centering
\caption{System Prompt}
\label{tab:system_prompt_small}

\begin{tcolorbox}[
    title=\textbf{Evaluation Prompt for PC}, 
    colframe=blue!60!black, 
    colback=white,           
    coltitle=white,          
    fonttitle=\bfseries, 
    width=\textwidth,        
    arc=2mm,                 
    boxrule=1.5pt            
]
\ttfamily \scriptsize 

  Watch this video carefully and evaluate whether it demonstrates physically plausible motion and interactions. Consider:\\
\hspace*{8mm} - gravity, momentum, friction, and material behavior;\\
\hspace*{8mm} - realistic contact, collision, grasping, bouncing, fluids, and deformation;\\
\hspace*{8mm} - temporal coherence without teleportation, jitter, or impossible shape changes.\\
Rate the video on a scale from 1 to 5, where 5 means full compliance and 1 means significant violations.\\

\end{tcolorbox}
\end{table*}

\begin{table*}[t]
\centering
\caption{System Prompt}
\label{tab:system_prompt_sa}

\begin{tcolorbox}[
    title=\textbf{Evaluation Prompt for SA}, 
    colframe=blue!60!black, 
    colback=white,           
    coltitle=white,          
    fonttitle=\bfseries, 
    width=\textwidth,        
    arc=2mm,                 
    boxrule=1.5pt            
]
\ttfamily \scriptsize 

   Watch this video carefully and evaluate whether it accurately depicts this caption:\\
  
  Caption: "\{caption\}"\\
  
  Consider whether the described objects are present and whether all described actions occur in the stated sequence or simultaneously
  as requested.\\
Rate the video on a scale from 1 to 5, where 5 means full compliance and 1 means significant violations.\\

\end{tcolorbox}
\end{table*}

\end{document}